\documentclass{article}
\usepackage{iclr2027_conference,times}

\usepackage{amsmath,amssymb,amsfonts,amsthm,bm}
\usepackage{hyperref}
\hypersetup{hidelinks}
\usepackage{url}
\usepackage{graphicx}
\usepackage{booktabs}
\usepackage{subcaption}
\usepackage{xcolor}
\usepackage{microtype}
\usepackage{enumitem}

\graphicspath{{figure/}}

\newtheorem{proposition}{Proposition}

\title{Awakening Verbalizer Forensics: Training-Free Readout Alignment for AI-Generated Image Detection in MLLMs}

\author{%
Changshuo Wang$^{1,2}$, Jiangming Wang$^{2}$, Ke-Yue Zhang$^{2}$, Mingyi Zhu$^{1,2}$, \\[2pt]
\textbf{Taiping Yao$^{2}$, Shouhong Ding$^{2}$, Ran Yi$^{1}$, Lizhuang Ma$^{1}$} \\[6pt]
\normalfont $^{1}$Shanghai Jiao Tong University \quad $^{2}$Tencent Youtu Lab
}

\iclrfinalcopy

\begin{document}

\maketitle

\begin{abstract}
Multimodal large language models (MLLMs) show promise for AI-generated image detection, but existing approaches mainly fine-tune them with binary real/fake supervision that, even with explanatory objectives, easily overfits to training fake patterns and fails to generalize. We find that frozen MLLM representations already contain transferable forensic information that the pretrained verbalizer, \textit{i.e.}, vocabulary projection, does not fully exploit. We introduce Forensic Readout Alignment (FRA), which estimates a forensic direction with a boundary offset using real images and single generator's fake images, and encodes them into the vocabulary projection weights of the real/fake answer tokens, without updating the backbone or any gradient-based training. FRA preserves the original distance and midpoint between the two answer rows, keeping the fitted boundary calibrated against the rest of the vocabulary. Using the same training data as the evaluated methods, FRA achieves the best overall cross-generator detection performance, outperforming LoRA-based adaptations, and remains effective across different training generators, training-set sizes, and MLLM backbones. Overall, FRA provides a lightweight way to effectively awaken pretrained forensic capabilities, while preserving the backbone's general language and visual understanding capabilities.
\end{abstract}
\section{Introduction}
\label{sec:intro}

Detecting AI-generated images requires generalizing to generators unseen during training. Detectors that learn synthesis artifacts often overfit to a fixed generator family, degrading under new generation methods or post-processing~\citep{wang2020cnn,zhu2023genimage,li2025aigibench}. A natural remedy is to build detection on top of broadly pretrained visual representations, which capture generator-agnostic patterns and improve cross-generator transfer~\citep{ojha2023universal,liu2024fatformer,yan2024orthogonal}. Multimodal large language models (MLLMs) push this idea further: on top of strong visual priors, they offer a language interface that couples detection with human-readable explanation. To turn this potential into forensic performance, recent work adapts MLLMs through specialized supervision, feature integration, and auxiliary tasks~\citep{zhou2025holmes,lin2026deepvrm,xu2026genshield}. Nevertheless, real/fake data is far narrower than MLLM pretraining corpora, so gradient-based adaptation readily overfits the training fake patterns and erodes the generalization that MLLMs were meant to provide. Before committing to further adaptation, however, \textbf{one may ask a more fundamental question}: \textit{how much forensic capability already lives inside a frozen MLLM, and how can we effectively harness this latent potential for detection while keeping the model's general capabilities intact?}

\begin{figure}[t]
\centering
\includegraphics[width=\textwidth]{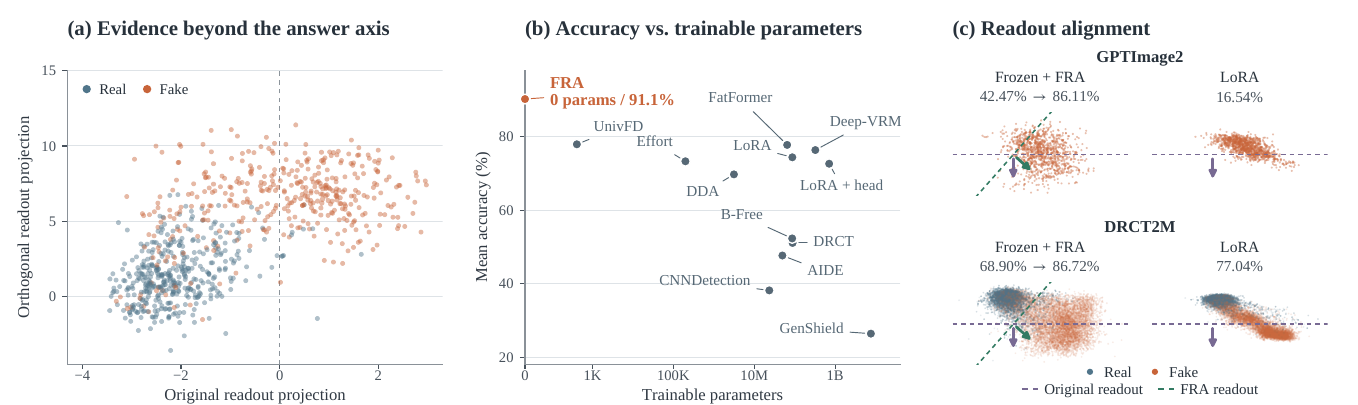}
\caption{\textbf{Frozen MLLMs may already carry forensic evidence, and a training-free readout realignment can turn it into strong detection.} (a) Frozen Qwen3-VL features projected onto the original answer direction and an orthogonal direction estimated from the training data. The dashed line marks the original decision boundary. (b) Mean accuracy across seven benchmarks versus trainable parameters using the same training data. (c) Frozen features with the original and FRA readouts (left) and LoRA-adapted features with the original readout (right) on GPTImage2 and DRCT2M. Arrows indicate the directions of increasing fake scores.}
\label{fig:bottleneck}
\vspace{-3mm}
\end{figure}

To address this question, we probe a frozen Qwen3-VL, comparing the forensic information encoded in its representations with that exposed by its original readout. In fact, the resulting forensic score is the inner product of the final hidden state and a readout vector given by the fake-minus-real difference between the answer-token vectors in the vocabulary output layer. Figure~\ref{fig:bottleneck}(a) projects frozen features from unseen benchmarks onto a two-dimensional score space defined by the original readout direction and an orthogonal reference direction. Notably, real and fake samples overlap along the original readout direction, and the corresponding decision boundary (dashed line) fails to separate them. However, the two-dimensional view reveals class structure, suggesting that discriminative information is retained in the representations but poorly captured by the original readout. 

We refer to this mismatch as \textbf{forensic verbalizer misalignment}: the pretrained verbalizer's readout direction is poorly aligned with a forensic discriminative direction in the frozen MLLM representation space. To resolve this mismatch with negligible impact on the MLLM's general capabilities, we propose \textbf{Forensic Readout Alignment (FRA)}, a lightweight training-free method that estimates a forensic direction and a boundary offset from a small set of real images and fake images from a single generator, and encodes them into the verbalizer's answer-token rows while leaving the backbone frozen. As shown in Figure~\ref{fig:bottleneck}(b) and Table~\ref{tab:main-comparison}, FRA achieves higher mean accuracy across seven cross-generator benchmarks than the state-of-the-art detectors, using the same training data but requiring zero trainable parameters and no gradient-based training. To reveal the underlying mechanism, Figure~\ref{fig:bottleneck}(c) compares the feature geometries and decision boundaries of FRA and LoRA on GPTImage2 and DRCT2M. Although parameter-efficient, LoRA still modifies the backbone, adjusting the learned representations to fit training fake patterns, potentially overfitting to these patterns when data are limited. In contrast, FRA preserves the pretrained informative representation space and uses the training data only to estimate a forensic decision boundary. This readout-level alignment is less data-demanding than reshaping the underlying representations, making FRA better suited to generalization from a narrow range of training forgeries to unseen generators.

Overall, FRA turns the forensic evidence available in a frozen MLLM into a detector through its existing verbalizer. This shows that MLLMs can serve as effective cross-generator detectors by simply realigning their vocabulary readouts, without learning new forensic representations. Our main contributions are listed as follows:
\begin{itemize}[leftmargin=1.35em,itemsep=0.15em,topsep=0.25em]
\item We identify forensic verbalizer misalignment: frozen MLLM representations already contain transferable forensic information, but their pretrained vocabulary readouts do not fully exploit it. This finding motivates readout alignment rather than learning new forensic representations.
\item We propose FRA, a novel verbalizer-based approach to forensic detection with frozen MLLMs. Without gradient-based training, FRA fits a forensic direction and boundary offset from real images and single-generator fakes in closed form, encoding both into the real/fake token rows while preserving their distance and midpoint.
\item We show that FRA achieves the best overall performance across seven benchmarks covering diverse unseen generators. Further experiments with different training generators, training-set sizes, and MLLM backbones validate its robustness and computational efficiency.
\end{itemize}

\section{Related Work}
\label{sec:related}

\subsection{Traditional AI-generated image detection}
\label{sec:related-general}
Traditional detectors typically distinguish real from generated images using task-specific decision rules or classifiers. Early methods learn synthesis artifacts with convolutional networks and data augmentation~\citep{wang2020cnn}. Reconstruction-based methods exploit pretrained generative models: DIRE~\citep{wang2023dire} uses diffusion reconstruction error, while AEROBLADE~\citep{ricker2024aeroblade} uses autoencoder reconstruction error to detect latent-diffusion images without detector training. Recent methods use pretrained representations. UnivFD~\citep{ojha2023universal} and Gaussian discriminant analysis~\citep{wang2024baseline} use frozen CLIP features with linear and statistics-based readouts, respectively. FatFormer~\citep{liu2024fatformer} introduces forgery-aware adapters and vision--language alignment; Effort~\citep{yan2024orthogonal} adapts representations through orthogonal subspaces. AIDE~\citep{yan2025sanity} combines OpenCLIP features with local artifacts and noise cues. DRCT~\citep{chen2024drct} uses diffusion reconstruction and contrastive training, while DINOv2-based B-Free~\citep{guillaro2025bfree} and DDA~\citep{chen2025dual} improve generalization through bias-reduced data construction and pixel--frequency alignment, respectively. Despite these advances, detection cues may miss semantic inconsistencies in objects, scene structure, or contextual relationships.

\subsection{MLLM-based AI-generated image detection}
\label{sec:related-mllm}
MLLM-based methods use pretrained semantic knowledge to assess image authenticity. AIGI-Holmes~\citep{zhou2025holmes} combines visual experts with instruction tuning, preference optimization, and collaborative decoding. Deep-VRM~\citep{lin2026deepvrm} injects low-level visual features into intermediate language-model layers to improve forensic signal perception. GenShield~\citep{xu2026genshield} combines detection with artifact correction through joint training and a visual reasoning curriculum. Such feature integration and multi-stage training increase adaptation complexity, while task-specific supervision may encourage overfitting to training forgery patterns and limit transfer to unseen generators. FRA instead aligns the readout by editing only the existing real/fake token rows, with the backbone frozen. This uses pretrained representations without extensive task-specific training or additional forensic modules, reducing the risk of overfitting to training forgery patterns.

\section{Forensic Readout Alignment}
\label{sec:method}

\subsection{Overview}
\label{sec:method-overview}
\begin{figure}[!t]
\centering
\includegraphics[width=\textwidth]{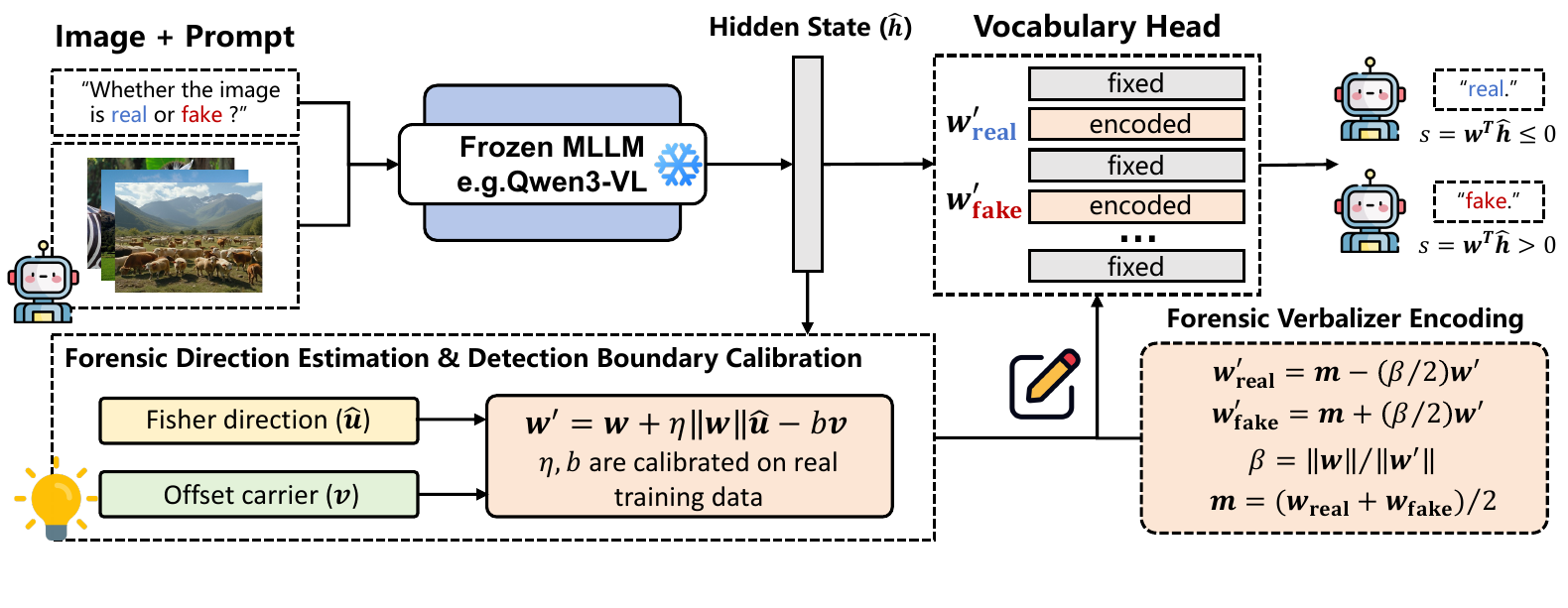}
\vspace{-5mm}
\caption{\textbf{FRA overview.} The upper path performs inference with a frozen MLLM and a modified vocabulary head. The lower branch estimates the forensic direction, carrier, and calibration coefficients once from training data. The complete readout is positively scaled and encoded into the answer tokens, preserving their original midpoint and distance while leaving all other weights fixed.}
\label{fig:method-overview}
\end{figure}

As shown in Figure~\ref{fig:method-overview}, FRA adapts the real/fake readout of a frozen MLLM while keeping image representations fixed. For an image $x$ and a fixed detection prompt, let $\hat{\bm{h}}(x)\in\mathbb{R}^D$ denote the final-layer hidden state input to the frozen MLLM's vocabulary head, and $\bm{w}_{\mathrm{real}}$ and $\bm{w}_{\mathrm{fake}}$ its answer-token rows. Decoding restricted to these tokens predicts fake if
\begin{equation}
    s(x)=\bm{w}^{\top}\hat{\bm{h}}(x)>0,
    \qquad
    \bm{w}=\bm{w}_{\mathrm{fake}}-\bm{w}_{\mathrm{real}}.
    \label{eq:score}
\end{equation}
The verdict depends on a single readout direction $\bm{w}$. The bias-free output layer places the boundary through the origin, so scaling $\bm{w}$ alone cannot shift it.

FRA modifies this readout to capture forensic cues and calibrate the threshold while keeping image representations fixed:
\begin{equation}
    \bm{w}'=\bm{w}+\eta\lVert\bm{w}\rVert\hat{\bm{u}}-b\bm{v}.
    \label{eq:aligned}
\end{equation}
Here, $\hat{\bm{u}}$ is a unit forensic direction estimated from real and fake images, and $\eta$ controls its contribution. The carrier direction $\bm{v}$ has nearly constant projection $\bm{v}^{\top}\hat{\bm{h}}(x)$ across training images, so $-b\bm{v}$ approximates a threshold shift without an explicit bias. Both $\eta$ and $b$ are calibrated using real images.

FRA positively rescales the complete readout and writes it into the real/fake vocabulary rows, preserving their original midpoint and distance while keeping all other weights frozen. The following subsections detail the computation of these quantities and the readout's encoding into the verbalizer.

\subsection{Forensic Direction Estimation}
\label{sec:method-direction}
Given frozen hidden states $\{(\hat{\bm{h}}_i,y_i)\}_{i=1}^{n}$ from real ($y_i=0$) and fake ($y_i=1$) training images, we define $\bm{D}$ as the diagonal matrix of per-dimension standard deviations across these features. In standardized coordinates, $\mu_0$ and $\mu_1$ denote the class means, and $S_w$ is the pooled within-class covariance. We estimate a regularized Fisher direction~\citep{fisher1936measurements} from these labeled features and map it back to the original coordinates:
\begin{equation}
    \tilde{{\bm{u}}}
    ={\bm{D}}^{-1}\left(S_w+\lambda\,\tfrac{\operatorname{tr}S_w}{D}\,{\bm{I}}\right)^{-1}\!(\mu_1-\mu_0),
    \qquad
    \hat{{\bm{u}}}=\tilde{{\bm{u}}}/\lVert\tilde{{\bm{u}}}\rVert.
    \label{eq:fisher}
\end{equation}
This separates the class means while accounting for within-class variation. Scaling shrinkage by the average eigenvalue of $S_w$ makes $\lambda$ scale-free. The factor ${\bm{D}}^{-1}$ restores the original coordinates before normalization. Notably, only the readout direction is estimated, with the backbone frozen.

\subsection{Detection Boundary Calibration}
\label{sec:method-offset}
To encode an offset through the existing output layer, we seek a carrier whose projection stays close to one. Given mean $\mu\ne0$ and positive-definite covariance $\Sigma$ in readout coordinates, the direction minimizing projection variance subject to unit mean is
\begin{equation}
    {\bm{v}}
    =\operatorname*{arg\,min}_{{\bm{a}}:\;{\bm{a}}^\top\mu=1}{\bm{a}}^\top\Sigma{\bm{a}}
    =\frac{\Sigma^{-1}\mu}{\mu^\top\Sigma^{-1}\mu}.
    \label{eq:vconst}
\end{equation}
FRA uses its ridge-regularized empirical counterpart, whose fitted projections concentrate near their unit mean and remain positive on training images (Appendix~\ref{sec:app-training-diagnostics}). A linear term along this direction therefore approximates a constant readout offset.

We set $\eta$ by matching the standard deviations of the original and added forensic score terms on real training images:
\begin{equation}
    \eta=\frac{\operatorname{sd}\!\left({\bm{w}}^\top\hat{{\bm{h}}}\right)}
              {\lVert{\bm{w}}\rVert\;\operatorname{sd}\!\left(\hat{{\bm{u}}}^\top\hat{{\bm{h}}}\right)}.
    \label{eq:eta}
\end{equation}
To compute the boundary offset $b$, we first normalize the combined score by the carrier projection for each of the $n_0$ real training images:
\[
    \zeta_i=
    \frac{\left({\bm{w}}+\eta\lVert{\bm{w}}\rVert
    \hat{{\bm{u}}}\right)^\top\hat{{\bm{h}}}_i}
    {{\bm{v}}^\top\hat{{\bm{h}}}_i}.
\]
We then set $b$ to an upper-tail order statistic of these normalized scores:
\begin{equation}
    b=\zeta_{(k)},
    \qquad
    k=\left\lceil(n_0+1)(1-\alpha)\right\rceil.
    \label{eq:b}
\end{equation}
Here $\zeta_{(1)}\le\dots\le\zeta_{(n_0)}$, $k\le n_0$, and $\alpha$ sets the upper-tail level for real training images. Since the fitted carrier projections are positive on these images, subtracting $b{\bm{v}}$ from the combined readout weights makes the aligned score positive exactly when $\zeta_i>b$. The direction, carrier, and coefficients are all estimated from the training data, without validation-based search or use of additional data.

\subsection{Forensic Verbalizer Encoding}
\label{sec:method-encoding}
We encode the fitted forensic readout into the answer-token weights. Since its magnitude affects competition with the rest of the vocabulary, we first rescale it to match the original distance between the answer-token weight vectors while preserving their midpoint:
\begin{equation}
    {\bm{m}}=\frac{{\bm{w}}_{\mathrm{fake}}+{\bm{w}}_{\mathrm{real}}}{2},
    \qquad
    \beta=\frac{\lVert{\bm{w}}\rVert}{\lVert{\bm{w}}'\rVert}.
    \label{eq:encoding-scale}
\end{equation}
The encoded weights for the real and fake answer tokens are
\begin{equation}
    {\bm{w}}_{\mathrm{real}}'={\bm{m}}-\frac{\beta}{2}{\bm{w}}',
    \qquad
    {\bm{w}}_{\mathrm{fake}}'={\bm{m}}+\frac{\beta}{2}{\bm{w}}'.
    \label{eq:edit}
\end{equation}
Their logit difference is $\beta{\bm{w}}'^\top\hat{{\bm{h}}}(x)$. Scaling the entire readout, including its carrier offset, by a positive factor preserves the fitted boundary and score ordering. Among all weight pairs with difference $\beta{\bm{w}}'$, retaining the original midpoint minimizes the total squared change.

The midpoint and scale follow directly from the original verbalizer weights and fitted readout. All other vocabulary head weights and the backbone remain fixed. Fitting requires two $D\times D$ linear solves, while encoding uses only vector operations and requires no gradient computation. When $\eta=b=0$, the original verbalizer weights are recovered.

At a fixed prefix, hidden states and all non-answer token logits remain unchanged. However, changing the answer-token logits affects probabilities across the vocabulary through softmax normalization and may influence subsequent generation. We therefore empirically assess answer behavior preservation in Section~\ref{sec:exp-behavior}.

\section{Experiments}
\label{sec:exp}

\subsection{Experimental setup}
\label{sec:exp-setup}

\paragraph{Datasets and metrics.}
We use $2{,}500$ class-balanced training images from GenImage~\citep{zhu2023genimage}, with Stable Diffusion v1.4 (SD1.4) as the training generator. We evaluate on sampled subsets of seven benchmarks: AIGINow~\citep{chen2026aligngemini}, DRCT2M~\citep{chen2024drct}, EvalGEN~\citep{chen2025dual}, GPTImage2~\citep{zewde2026gptimage2}, MNW~\citep{roca2026mnw}, T2ICoReBench~\citep{li2026t2icorebench}, and Chameleon~\citep{yan2025sanity}. We report accuracy (ACC), equivalent to fake recall on generated-only subsets. Mean averages subset scores equally within each benchmark, then equally across the benchmarks in each comparison. The main detector comparisons use all seven benchmarks; other tables and figures specify their evaluation scope.

\paragraph{Implementation details.}
FRA fits the frozen Qwen3-VL-8B-Instruct~\citep{bai2025qwen3vl} readout in closed form, with default Fisher shrinkage $\lambda=0.1$, carrier ridge $\rho=10^{-3}$, and tail level $\alpha=0.05$ on real training images. All detection parameters follow the estimation rules in Section~\ref{sec:method}. Detection comparisons use the fitted linear readout; answer-behavior experiments use full-vocabulary outputs after write-back, with scale fixed by Eq.~(\ref{eq:encoding-scale}). Trainable baselines in Table~\ref{tab:main-comparison} share the training images and binary labels. DRCT~\citep{chen2024drct}, DDA~\citep{chen2025dual}, and B-Free~\citep{guillaro2025bfree} detection variants ($^\dagger$) omit additional reconstruction- or synthesis-based training-data construction. Deep-VRM and GenShield ($^\ddagger$) use binary supervision, retaining two-stage adaptation and the Only Det. setting, respectively.

We train two rank-$32$ LoRA variants on the attention and MLP projections of Qwen3-VL's language model, with frozen (LoRA) or jointly trained (LoRA + head) unembedding. Both are trained for one epoch with answer-token cross-entropy, using AdamW with a learning rate of $2\times10^{-5}$ and an effective batch size of $32$.

Figure~\ref{fig:bottleneck}(a) uses the Fisher component estimated from training data, orthogonal to the original answer-row difference, with normalization using real training images and equal samples per class and benchmark. Figure~\ref{fig:bottleneck}(b) reports the mean performance across seven benchmarks and the number of parameters optimized by
gradient descent, as listed in Table~\ref{tab:main-comparison}. For Deep-VRM, we sum the parameter counts across both stages. Figure~\ref{fig:bottleneck}(c) projects frozen features onto the plane spanned by the original and FRA readouts. The LoRA variant retains the original vocabulary head.

\subsection{Generalization evaluation}
\label{sec:exp-comparison}

\paragraph{Performance comparison using the same training data.}
We compare FRA with CNNDetection~\citep{wang2020cnn}, UnivFD~\citep{ojha2023universal}, FatFormer~\citep{liu2024fatformer}, AIDE~\citep{yan2025sanity}, DRCT~\citep{chen2024drct}, Effort~\citep{yan2024orthogonal}, B-Free~\citep{guillaro2025bfree}, DDA~\citep{chen2025dual}, Deep-VRM~\citep{lin2026deepvrm}, and \mbox{GenShield}~\citep{xu2026genshield}, the frozen Qwen3-VL-8B reference, and two LoRA controls under identical downstream training images and binary supervision to compare their use of the training set.

\begin{table}[!t]
\centering
\caption{\textbf{Performance comparison using the same training data.}
Trainable baselines and FRA use the same $2{,}500$ training images and binary labels.
Scores (\%) follow the benchmark aggregation in Section~\ref{sec:exp-setup}; Mean equally averages the seven benchmarks. Train. params counts gradient-optimized parameters. Bold and underlined scores mark the best and second-best results. $^\dagger$ marks detection variants without additional training-data construction; $^\ddagger$ marks binary-supervision adaptations.}
\label{tab:main-comparison}
\begingroup
\small
\setlength{\tabcolsep}{2.5pt}
\renewcommand{\arraystretch}{1.2}
\resizebox{\textwidth}{!}{%
\begin{tabular}{@{}lc*{8}{c}@{}}
\toprule
\multicolumn{1}{c}{Method} & \shortstack{Train.\\params} & AIGINow & DRCT2M & EvalGEN & GPTImage2 & MNW & T2ICoReBench & Chameleon & Mean $\uparrow$ \\
\midrule
CNNDetection & 23.510\,M & 52.58 & 67.87 & 47.73 & 7.73 & 13.85 & 22.08 & 55.36 & 38.17 \\
UnivFD & 769 & 82.14 & 74.90 & 96.14 & \underline{77.30} & \underline{77.66} & 83.26 & 54.21 & \underline{77.94} \\
FatFormer & 64.975\,M & 72.17 & 72.31 & 95.91 & 71.43 & 71.51 & 85.41 & 75.68 & 77.77 \\
AIDE & 49.548\,M & 65.69 & 65.02 & 57.73 & 15.75 & 27.63 & 40.96 & 60.89 & 47.67 \\
DRCT$^\dagger$ & 88.618\,M & 63.75 & 71.21 & 65.45 & 8.02 & 37.91 & 49.84 & 61.39 & 51.08 \\
Effort & 0.199\,M & 88.00 & \underline{82.17} & \textbf{99.32} & 29.75 & 71.69 & 81.45 & 60.85 & 73.32 \\
B-Free$^\dagger$ & 86.527\,M & 55.17 & 39.44 & 94.32 & 2.84 & 45.66 & 76.90 & 51.90 & 52.32 \\
DDA$^\dagger$ & 3.147\,M & 70.50 & 80.60 & 95.23 & 23.19 & 66.52 & 82.18 & 70.07 & 69.76 \\
\midrule
Deep-VRM$^\ddagger$ & 437.985\,M & 96.64 & 79.88 & \underline{97.95} & 26.22 & 67.63 & \underline{97.61} & 68.69 & 76.37 \\
GenShield (Only Det.)$^\ddagger$ & 7.633\,B & 50.00 & 65.62 & 12.73 & 0.00 & 2.09 & 3.42 & 50.94 & 26.40 \\
\midrule
Qwen3-VL-8B (LoRA) & 87.294\,M & \textbf{98.08} & 77.04 & 94.55 & 16.54 & 63.38 & 94.13 & \underline{77.10} & 74.40 \\
Qwen3-VL-8B (LoRA + head) & 709.624\,M & \underline{98.03} & 76.18 & 94.55 & 13.31 & 59.69 & 92.75 & 74.07 & 72.65 \\
Qwen3-VL-8B (frozen) & 0 & 81.72 & 68.90 & 69.32 & 42.47 & 48.06 & 79.10 & 75.11 & 66.38 \\
\textbf{FRA (ours)} & \textbf{0} & 92.94 & \textbf{86.72} & \underline{97.95} & \textbf{86.11} & \textbf{90.15} & \textbf{99.59} & \textbf{84.26} & \textbf{91.10} \\
\bottomrule
\end{tabular}%
}
\endgroup
\end{table}

FRA achieves the highest mean acc, ahead of UnivFD, and improves over frozen Qwen3-VL-8B on all seven benchmarks (Table~\ref{tab:main-comparison}). It leads on DRCT2M, GPTImage2, MNW, T2ICoReBench, and Chameleon, where the original MLLM is already competitive. These gains arise entirely from readout alignment, making existing representations more useful for cross-dataset detection.

The same-backbone LoRA controls perform strongly on AIGINow, but FRA scores higher on the remaining benchmarks, particularly GPTImage2 and MNW. Under this protocol, direct readout fitting thus provides broader transfer than the tested answer-token fine-tuning configurations while keeping the backbone frozen. The corresponding MNW breakdown in Appendix~\ref{sec:app-mnw-finegrained} further shows gains across the displayed generator families.

\paragraph{Performance comparison with released checkpoints.}
\label{sec:exp-released}
We evaluate released checkpoints on the same seven benchmarks using native preprocessing and default decision rules. They retain their original supervision; Table~\ref{tab:released-comparison} lists the generator counts. GenShield is omitted because a trained detector checkpoint was unavailable for this comparison. AIDE's count follows its published SD1.4 protocol, although its released checkpoint does not identify the training subset.

\begin{table}[!t]
\centering
\caption{\textbf{Performance comparison with released checkpoints.}
Scores (\%) on the same seven benchmarks as Table~\ref{tab:main-comparison};
Mean equally averages them. \#Gen. counts generators used for forensic
supervision, including reconstruction models; $^\S$ marks an inferred count.
Bold and underlined values mark the best and second-best results.}
\label{tab:released-comparison}
\begingroup
\small
\setlength{\tabcolsep}{3.5pt}
\renewcommand{\arraystretch}{1.2}
\resizebox{\textwidth}{!}{%
\begin{tabular}{@{}lc*{8}{c}@{}}
\toprule
\multicolumn{1}{c}{Method} & \#Gen. & AIGINow & DRCT2M & EvalGEN & GPTImage2 & MNW & T2ICoReBench & Chameleon & Mean $\uparrow$ \\
\midrule
CNNDetection & 1 & 49.36 & 49.98 & 4.77 & 0.10 & 0.31 & 1.17 & 49.98 & 22.24 \\
UnivFD & 1 & 52.36 & 61.86 & 22.95 & 4.79 & 9.11 & 15.82 & 50.98 & 31.12 \\
FatFormer & 1 & 51.67 & 51.99 & 40.00 & 7.24 & 12.06 & 20.32 & 51.06 & 33.48 \\
AIDE & 1$^\S$ & 67.42 & 62.56 & 97.05 & 4.89 & 29.72 & 84.25 & 61.74 & 58.23 \\
DRCT & 2 & 65.31 & 90.59 & 74.32 & 9.78 & 57.23 & 64.44 & 68.31 & 61.43 \\
Effort & 1 & 64.83 & 69.88 & 97.27 & 18.40 & 61.11 & 87.01 & 59.89 & 65.48 \\
B-Free & 1 & 61.92 & \textbf{99.21} & 84.55 & 22.99 & 69.29 & 77.22 & 76.72 & 70.27 \\
DDA & 1 & 70.06 & \underline{97.99} & 95.00 & 20.45 & 82.65 & 92.80 & 81.94 & 77.27 \\
\midrule
Deep-VRM & 4 & \textbf{95.53} & 87.51 & \textbf{100.00} & \underline{47.65} & \underline{86.15} & \underline{99.22} & \textbf{93.85} & \underline{87.13} \\
\midrule
Qwen3-VL-8B (frozen) & 0 & 81.72 & 68.90 & 69.32 & 42.47 & 48.06 & 79.10 & 75.11 & 66.38 \\
\textbf{FRA} & 1 & \underline{92.94} & 86.72 & \underline{97.95} & \textbf{86.11} & \textbf{90.15} & \textbf{99.59} & \underline{84.26} & \textbf{91.10} \\
\bottomrule
\end{tabular}%
}
\endgroup
\end{table}

FRA also achieves the highest Mean against released weights
(Table~\ref{tab:released-comparison}), leading on GPTImage2, MNW, and
T2ICoReBench. Deep-VRM leads on AIGINow, EvalGEN, and Chameleon, where FRA
ranks second; B-Free leads on DRCT2M. Released checkpoints thus retain
benchmark-specific strengths despite FRA's higher aggregate performance.

\paragraph{Transfer across MLLM backbones.}
\label{sec:exp-backbones}

We apply the same fitting procedure to each of the six MLLM backbones'
frozen hidden states, using identical training images and fixed hyperparameters.
Table~\ref{tab:backbone-comparison} compares their original and aligned
readouts on all seven benchmarks, including Chameleon.

\begin{table}[!t]
\centering
\caption{\textbf{Generalization across MLLM backbones.} Scores (\%) on the
seven benchmarks evaluated for all backbones.
Mean equally averages these benchmarks.
Bold marks the better readout per backbone.}
\label{tab:backbone-comparison}
\begingroup
\small
\setlength{\tabcolsep}{3.5pt}
\renewcommand{\arraystretch}{1.15}
\resizebox{\textwidth}{!}{%
\begin{tabular}{@{}ll*{8}{c}@{}}
\toprule
Backbone & Readout & AIGINow & DRCT2M & EvalGEN & GPTImage2 & MNW & T2ICoReBench & Chameleon & Mean $\uparrow$ \\
\midrule
Qwen3-VL-8B & Frozen & 81.72 & 68.90 & 69.32 & 42.47 & 48.06 & 79.10 & 75.11 & 66.38 \\
 & \textbf{FRA} & \textbf{92.94} & \textbf{86.72} & \textbf{97.95} & \textbf{86.11} & \textbf{90.15} & \textbf{99.59} & \textbf{84.26} & \textbf{91.10} \\
\midrule
Qwen3.5-9B & Frozen & 50.00 & 50.00 & 0.00 & 0.00 & 0.00 & 0.00 & 50.00 & 21.43 \\
 & \textbf{FRA} & \textbf{95.53} & \textbf{78.12} & \textbf{99.55} & \textbf{77.40} & \textbf{86.83} & \textbf{99.50} & \textbf{82.10} & \textbf{88.43} \\
\midrule
InternVL3.5-8B & Frozen & 68.61 & 58.42 & 39.77 & \textbf{47.06} & 17.42 & 53.51 & 62.34 & 49.59 \\
 & \textbf{FRA} & \textbf{97.75} & \textbf{80.74} & \textbf{94.55} & 45.89 & \textbf{52.00} & \textbf{97.67} & \textbf{69.38} & \textbf{76.85} \\
\midrule
deepseek-vl2-small & Frozen & 52.11 & 55.37 & 3.86 & 1.66 & 2.15 & 2.51 & 55.28 & 24.71 \\
 & \textbf{FRA} & \textbf{94.67} & \textbf{85.78} & \textbf{98.41} & \textbf{79.35} & \textbf{79.08} & \textbf{99.21} & \textbf{79.12} & \textbf{87.95} \\
\midrule
Kimi-VL-A3B-Instruct & Frozen & 52.08 & 54.41 & 2.27 & 2.45 & 1.78 & 2.53 & 59.23 & 24.96 \\
 & \textbf{FRA} & \textbf{91.47} & \textbf{83.07} & \textbf{91.36} & \textbf{82.09} & \textbf{68.00} & \textbf{94.70} & \textbf{80.60} & \textbf{84.47} \\
\midrule
GLM-4.6V-Flash & Frozen & 50.03 & 50.01 & 0.00 & 0.00 & 0.00 & 0.01 & 50.01 & 21.44 \\
 & \textbf{FRA} & \textbf{96.00} & \textbf{83.88} & \textbf{95.45} & \textbf{71.23} & \textbf{77.54} & \textbf{97.73} & \textbf{75.89} & \textbf{85.39} \\
\bottomrule
\end{tabular}%
}
\endgroup
\end{table}

FRA improves Mean for every backbone and scores on every benchmark for DeepSeek,
Kimi, and GLM, including those with low native generated-image recall.
These gains beyond Qwen and InternVL show that weak native detection can
coexist with transferable forensic information. Transfer still depends
on the backbone: Qwen3-VL has the highest Mean, GPTImage2 and MNW scores
vary across models, and InternVL3.5 remains slightly below its frozen
reference on GPTImage2.

\subsection{Ablation study}
\label{sec:exp-ablation}

Table~\ref{tab:component-ablation} tests the roles of direction, covariance,
and offset on Qwen3-VL-8B, with learned linear-probe and explicit scalar-bias
references. Table~\ref{tab:source-generator} varies the training generator
used to fit the readout.

\begin{table}[!t]
\centering
\begin{minipage}[t]{0.485\textwidth}
\vspace{0pt}
\centering
\captionsetup{justification=raggedright,singlelinecheck=false}
\caption{\textbf{Component ablations.} Qwen3-VL-8B accuracy (\%) on three
benchmarks. Mean averages the three displayed benchmarks.
Bias denotes an explicit scalar offset; bold marks column maxima.}
\label{tab:component-ablation}
\end{minipage}\hfill
\begin{minipage}[t]{0.485\textwidth}
\vspace{0pt}
\captionsetup{justification=raggedright,singlelinecheck=false}
\caption{\textbf{Effect of the training generator.} FRA scores (\%) with
different training generators. Mean averages the four displayed
benchmarks; bold marks column maxima.}
\label{tab:source-generator}
\end{minipage}
\par\nointerlineskip
\begin{minipage}[t]{0.485\textwidth}
\vspace{0pt}
\centering
\begingroup
\scriptsize
\setlength{\tabcolsep}{1.5pt}
\renewcommand{\arraystretch}{1.0}
\begin{tabular*}{\linewidth}{@{\extracolsep{\fill}}lcccc@{}}
\toprule
Variant & AIGINow & DRCT2M & EvalGEN & Mean $\uparrow$ \\
\midrule
Frozen & 81.72 & 68.90 & 69.32 & 73.31 \\
w/o direction & 83.06 & 70.08 & 72.05 & 75.06 \\
w/o covariance & 84.83 & 71.74 & 75.45 & 77.34 \\
w/o offset & 63.11 & 54.51 & 36.59 & 51.40 \\
\midrule
Linear probe & 92.31 & 83.13 & 92.59 & 89.34 \\
Fisher + bias & 87.78 & 82.37 & 94.17 & 88.10 \\
${\bm{w}}$ + Fisher + bias & 87.92 & 83.18 & 94.95 & 88.68 \\
\midrule
\textbf{FRA} & \textbf{92.94} & \textbf{86.72} & \textbf{97.95} & \textbf{92.54} \\
\bottomrule
\end{tabular*}
\endgroup
\space%
\end{minipage}\hfill
\begin{minipage}[t]{0.485\textwidth}
\vspace{0pt}
\centering
\begingroup
\scriptsize
\setlength{\tabcolsep}{1.2pt}
\renewcommand{\arraystretch}{1.0}
\begin{tabular*}{\linewidth}{@{\extracolsep{\fill}}lccccc@{}}
\toprule
Generator & AIGINow & DRCT2M & EvalGEN & \shortstack{T2ICoRe\\Bench} & Mean $\uparrow$ \\
\midrule
SD1.4 & 92.94 & 86.72 & \textbf{97.95} & 99.59 & 94.30 \\
SD1.5 & 93.53 & \textbf{86.92} & 97.73 & 99.51 & \textbf{94.42} \\
ADM & 88.11 & 83.47 & 90.68 & 92.55 & 88.70 \\
GLIDE & 85.97 & 86.15 & 95.68 & 98.32 & 91.53 \\
VQDM & 88.75 & 84.44 & 92.05 & 89.72 & 88.74 \\
Wukong & 93.50 & 85.59 & 97.05 & 99.10 & 93.81 \\
Midjourney & \textbf{94.28} & 85.99 & 97.73 & \textbf{99.64} & 94.41 \\
BigGAN & 88.92 & 86.08 & 87.27 & 92.16 & 88.61 \\
\bottomrule
\end{tabular*}
\endgroup
\end{minipage}
\end{table}

\paragraph{Direction and boundary placement.}
Without the forensic direction, performance stays close to the frozen model,
so offset adjustment alone does not recover FRA's gains. Omitting covariance
weakens performance across benchmarks; removing the offset causes the largest
drop, below the frozen reference. Thus, adding a direction without shifting
the boundary can impair detection, while fitting both yields the strongest
readout among these variants.

\paragraph{Alternative readouts.}
A learned linear probe and the explicit-bias controls improve over the frozen
readout. Retaining the original direction ${\bm{w}}$ modestly improves the
explicit-bias construction. FRA outperforms both the linear probe and this
stronger ${\bm{w}}$ + Fisher + bias control on all three benchmarks, supporting
the complete carrier-based readout among the evaluated implementations.

\paragraph{Sensitivity to the training generator.}
In Table~\ref{tab:source-generator}, SD1.4 (the default), SD1.5, Midjourney,
and Wukong yield similarly strong aggregate performance; GLIDE, ADM, VQDM,
and BigGAN score lower. DRCT2M is comparatively stable, while EvalGEN and
T2ICoReBench vary more, with BigGAN and VQDM respectively giving the weakest
results. Effective alignment therefore extends across training generators,
although generator choice still affects cross-benchmark transfer.

\subsection{Adaptation efficiency}
We analyze the computational cost of fitting the readout and how it scales with training-set size, assessing the efficiency of the fitting procedure as more training data become available.

\begin{table}[!t]
\centering
\begin{minipage}[t]{0.485\textwidth}
\vspace{0pt}
\centering
\captionsetup{justification=raggedright,singlelinecheck=false}
\caption{\textbf{Adaptation time.} Baseline training and FRA feature
extraction plus solve-and-write time. FRA's stages are listed below its total.}
\label{tab:adaptation-cost}
\begingroup
\small
\setlength{\tabcolsep}{7pt}
\renewcommand{\arraystretch}{1.18}
\begin{tabular}{@{}lcr@{}}
\toprule
Method & Epochs & Time (s) \\
\midrule
UnivFD & 17 & 318.5 \\
FatFormer & 6 & 421.1 \\
Effort & 25 & 480.5 \\
Deep-VRM & 2 + 4 & 1464.1 \\
\midrule
LoRA & 1 & 490.7 \\
LoRA + head & 1 & 491.6 \\
\midrule
Linear probe & -- & 71.2 \\
\textbf{FRA} & -- & \textbf{68.7} \\
\quad Feature extraction & -- & 68.3 \\
\quad Solve + write & -- & 0.4 \\
\bottomrule
\end{tabular}
\endgroup
\space%
\end{minipage}\hfill
\begin{minipage}[t]{0.485\textwidth}
\vspace{0pt}
\centering
\includegraphics[width=\linewidth]{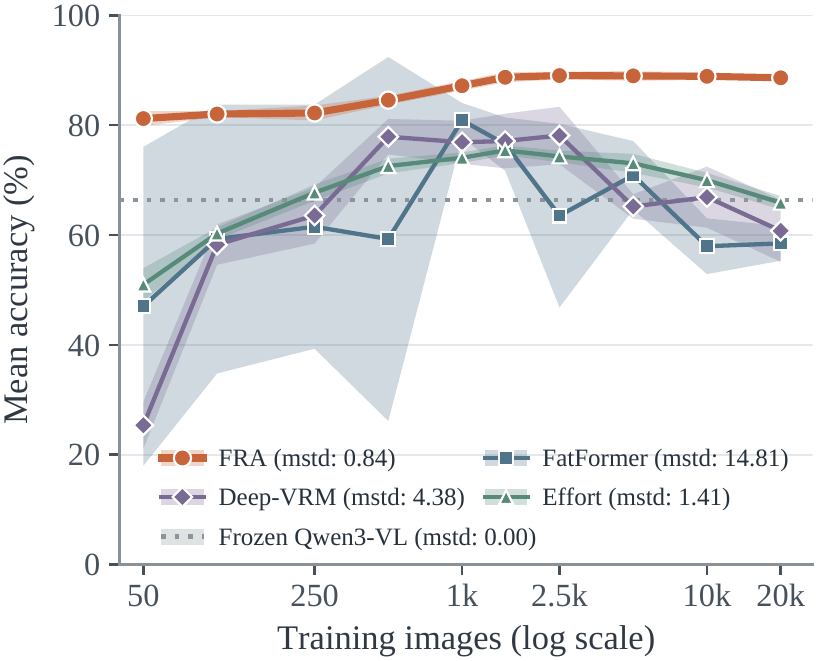}
\captionsetup{justification=raggedright,singlelinecheck=false}
\captionof{figure}{\textbf{Data efficiency.} Mean
accuracy over seven benchmarks.}
\label{fig:source-efficiency}
\end{minipage}
\end{table}

\paragraph{Computation cost.}
Table~\ref{tab:adaptation-cost} includes feature extraction, the closed-form solve, and the two-row write. FRA has the lowest reported adaptation time, with a total close to that of linear probing. Most of its cost comes from extracting frozen source features; fitting the readout and matching the answer-row distance add little overhead.

\paragraph{Data efficiency.}
Figure~\ref{fig:source-efficiency} compares seven-benchmark mean accuracy
for FRA, FatFormer, Deep-VRM, and Effort at matched training-data budgets.
Lines and bands show means and standard deviations over five runs per budget;
legend values average these deviations across budgets, in percentage points.
The dotted line is the fixed frozen Qwen3-VL reference. FRA re-estimates
the statistics from each training set with fixed estimation rules.

FRA has the highest mean accuracy throughout the evaluated range, improving with training-set size before reaching a broad plateau, and the lowest budget-averaged standard deviation among adapted methods. FatFormer varies widely across runs, especially with limited data; Deep-VRM's mean fluctuates across budgets. Effort is more consistent across runs, but its early gains diminish as the training set grows. Additional sensitivity results in Appendix~\ref{sec:app-readout-sensitivity} show stable performance across the tested carrier ridges and a plateau around the scale estimated from the training data.

\begin{table}[!t]
\centering
\begin{minipage}[t]{0.45\textwidth}
\vspace{0pt}
\captionsetup{justification=raggedright,singlelinecheck=false}
\caption{\textbf{Answer behavior preservation.} Agreement (\%) with each model's frozen backbone: first-token selections on $90$ questions and exact generation matches on $300$ questions.}
\label{tab:answer-behavior}
\end{minipage}\hfill
\begin{minipage}[t]{0.55\textwidth}
\vspace{0pt}
\captionsetup{justification=raggedright,singlelinecheck=false}
\caption{\textbf{Full MLLM versus vision-only features.} Scores (\%) with
FRA on three benchmarks. Each cell reports MLLM / ViT; bold marks the
better result per pair. Backbone sizes follow Table~\ref{tab:backbone-comparison}.}
\label{tab:mllm-vit-main}
\end{minipage}
\par\nointerlineskip
\begin{minipage}[t]{0.42\textwidth}
\vspace{0pt}
\centering
\begingroup
\footnotesize
\setlength{\tabcolsep}{2pt}
\renewcommand{\arraystretch}{1.15}
\begin{tabular*}{\linewidth}{@{\extracolsep{\fill}}@{}lcc@{}}
\toprule
Method & First token & Generation \\
\midrule
Frozen & 100.00 & 100.00 \\
LoRA & 96.67 & 54.00 \\
LoRA + head & 96.67 & 42.00 \\
Deep-VRM & 55.56 & 71.00 \\
\midrule
\textbf{FRA} & \textbf{100.00} & \textbf{100.00} \\
\bottomrule
\end{tabular*}
\endgroup
\end{minipage}\hfill
\begin{minipage}[t]{0.55\textwidth}
\vspace{0pt}
\centering
\begingroup
\footnotesize
\setlength{\tabcolsep}{2pt}
\renewcommand{\arraystretch}{1.15}
\begin{tabular*}{\linewidth}{@{\extracolsep{\fill}}lccc@{}}
\toprule
Backbone & GPTImage2 & MNW & Chameleon \\
\midrule
Qwen3-VL & \textbf{86.11} / 30.82 & \textbf{90.15} / 75.82 & \textbf{84.26} / 79.19 \\
Qwen3.5 & \textbf{77.40} / 24.07 & \textbf{86.83} / 83.88 & \textbf{82.10} / 76.45 \\
InternVL3.5 & \textbf{45.89} / 43.74 & 52.00 / \textbf{60.31} & \textbf{69.38} / 66.34 \\
DeepSeek-VL2 & \textbf{79.35} / 22.50 & \textbf{79.08} / 64.49 & \textbf{79.12} / 70.09 \\
Kimi-VL & \textbf{82.09} / 37.87 & 68.00 / \textbf{85.97} & \textbf{80.60} / 75.28 \\
GLM-4.6V & \textbf{71.23} / 31.80 & 77.54 / \textbf{90.34} & \textbf{75.89} / 70.44 \\
\bottomrule
\end{tabular*}
\endgroup
\end{minipage}
\end{table}

\subsection{Answer behavior preservation}
\label{sec:exp-behavior}
\paragraph{Evaluation settings.}
We compare the highest-scoring first token over the full vocabulary with the frozen model on $90$ non-forensic questions across six categories under a fixed image context. Agreement measures consistency with the frozen model, not correctness. We also measure exact greedy-generation agreement on $300$ ordinary questions across the same six categories, generating at most $64$ new tokens. On $120$ forensic prompts, we check whether the highest-scoring first token is real or fake without restricting the vocabulary. All questions are used only for evaluation. FRA and the LoRA controls use frozen Qwen3-VL-8B as their reference. Deep-VRM is compared with its own frozen Qwen2.5-VL-7B reference for both agreement metrics.

\paragraph{Preserving ordinary answers.}
FRA matches the frozen model on all $90$ ordinary first-token selections and all $300$ short generations (Table~\ref{tab:answer-behavior}). Generation agreement is $54.0\%$ for LoRA, $42.0\%$ for LoRA + head, and $71.0\%$ for Deep-VRM; these methods also change some first-token selections. These results concern only the tested questions and generation lengths.

\paragraph{Competition with the full vocabulary.}
FRA selects real or fake on all $120$ forensic prompts without restricting the vocabulary. This measures answer-format compliance, not detection accuracy. At a fixed prefix, FRA leaves hidden representations and non-answer token logits unchanged. However, the edited answer tokens may outrank the original top token. The quantitative results above assess ordinary answer preservation, with additional qualitative comparisons provided in Appendix~\ref{sec:app-qualitative}.

\subsection{Full MLLM versus its vision encoder}
\label{sec:exp-mllm-vit}
Table~\ref{tab:mllm-vit-main} compares FRA on each frozen MLLM's final
representations and its frozen vision-encoder features. Full MLLMs perform
better on GPTImage2 and Chameleon for every backbone, while vision-only
features perform better on MNW for InternVL, Kimi, and GLM. These results
suggest that language-model processing can improve visual features for
detection, with benefits varying across data distributions. This motivates
aligning the answer verbalizer to better access forensic signals in MLLM. Table~\ref{tab:mllm-vit-comparison} in
Appendix~\ref{sec:app-mllm-vit} provides the full seven-benchmark comparison.

\section{Conclusion and Limitations}
\label{sec:discussion}
\label{sec:conclusion}

Frozen MLLM features contain transferable forensic signals that FRA accesses
through a task-specific readout. Adjusting the readout direction and decision
boundary yields strong aggregate detection performance without updating the
backbone. FRA encodes the aligned detector into the vocabulary while matching
the original answer-row distance, preserving ordinary answers on the
evaluated prefixes and short generations. These findings support direct
readout alignment as an effective approach to adapting frozen MLLMs for
detection. These findings also point to directions for further study. Evaluating answer
preservation beyond the current question set and generation lengths would
help assess its broader applicability. Further analysis could clarify factors underlying the observed transfer gains, while more efficient feature
extraction and deployment could reduce MLLM inference costs.

\bibliographystyle{iclr2027_conference}
\bibliography{refs}

\clearpage
\appendix
\section{Supporting Readout Analysis}
\label{sec:app-analysis}

This appendix provides the loss decomposition, carrier characterization,
and answer-row construction that support Section~\ref{sec:method}.

\subsection{What answer-token supervision observes}
\label{sec:app-readout}

Let $y=0$ denote real images and $y=1$ generated images. Write
$\varepsilon(x)$ for the probability mass outside the two answer verbalizers
at the evaluated prefix. Conditioning on the answer pair separates its
relative preference from competition with the rest of the vocabulary.

\begin{proposition}[What the objective can observe]
\label{prop:bottleneck}
The answer-token cross-entropy satisfies
\begin{equation}
    \mathcal{L}(x,y)
    =\ell\!\left({\bm{w}}^\top\hat{{\bm{h}}}(x),y\right)
      -\log\!\left(1-\varepsilon(x)\right),
    \label{eq:factorization}
\end{equation}
where $\ell(s,y)=\log(1+e^s)-ys$ is binary logistic loss.
At a fixed readout, the conditional loss is invariant to any
$\Delta{\bm{h}}\perp{\bm{w}}$. If the leakage before and after the
perturbation is at most $\bar\varepsilon<1$, the change in full-vocabulary
loss has magnitude at most $-\log(1-\bar\varepsilon)=O(\bar\varepsilon)$.
\end{proposition}

\begin{proof}
The probability of the correct token is the mass on the answer pair,
$1-\varepsilon(x)$, multiplied by the conditional probability of that token.
The conditional fake probability is
$\sigma({\bm{w}}^\top\hat{{\bm{h}}}(x))$; taking the negative logarithm
gives Eq.~(\ref{eq:factorization}). An orthogonal perturbation leaves this
scalar score unchanged. The remaining term lies in
$[0,-\log(1-\bar\varepsilon)]$ before and after the perturbation, which
bounds its change.
\end{proof}

When leakage is small, the scalar term approximates the full answer loss.
With a frozen output layer, LoRA must modify the representation to route
information through the inherited direction. FRA instead estimates that
direction from the frozen features and adjusts the boundary. The
decomposition explains this design choice without asserting that a fixed
readout prevents representation adaptation from succeeding.

\subsection{The carrier and its source variation}
\label{sec:app-carrier}

For a nonzero source mean $\mu$ and positive-definite covariance $\Sigma$,
Eq.~(\ref{eq:vconst}) minimizes projection variance under a unit-mean
constraint. This characterization describes when the linear carrier can
approximate a constant offset.

\begin{proposition}[When an offset is available]
\label{prop:offset}
The minimizer in Eq.~(\ref{eq:vconst}) has
$\mathbb{E}[{\bm{v}}^\top\hat{{\bm{h}}}]=1$ and
\begin{equation}
    \mathrm{Var}\!\left({\bm{v}}^\top\hat{{\bm{h}}}\right)
    =\frac{1}{\mu^\top\Sigma^{-1}\mu},
    \qquad
    \mathrm{cv}\!\left({\bm{v}}^\top\hat{{\bm{h}}}\right)
    =\frac{1}{\sqrt{\mu^\top\Sigma^{-1}\mu}},
    \label{eq:cv}
\end{equation}
where $\mathrm{cv}$ denotes the coefficient of variation.
\end{proposition}

\begin{proof}
The stationary condition for minimizing ${\bm{a}}^\top\Sigma{\bm{a}}$
subject to ${\bm{a}}^\top\mu=1$ gives ${\bm{a}}$ proportional to
$\Sigma^{-1}\mu$. The constraint fixes the normalization in
Eq.~(\ref{eq:vconst}), and positive definiteness makes this minimizer unique.
Substitution into the quadratic form yields the variance. The mean is one,
so its standard deviation is also its coefficient of variation.
\end{proof}

The projection is stable when the mean is far from the origin relative to
the source spread, as measured by its Mahalanobis norm. The term
$-b{\bm{v}}^\top\hat{{\bm{h}}}$ then approximates $-b$, with source
root-mean-square variation $|b|/\sqrt{\mu^\top\Sigma^{-1}\mu}$. The
implemented carrier uses ridge-regularized empirical statistics; the
population expression characterizes the construction under its stated
covariance assumptions.

\subsection{Default fitted readout}
\label{sec:app-fitted-readout}

For the default Qwen3-VL-8B detector, the training set contains $2{,}500$
class-balanced images, including $n_0=1{,}250$ real photographs. With
$\alpha=0.05$, the fitted coefficients in Eqs.~(\ref{eq:eta}) and
(\ref{eq:b}) are $\eta=40.14$ and $b=-45.43$. The write-back uses
$\beta=0.0248874249$, determined by the original answer-row distance and
the norm of the complete fitted readout.
The output layer contains $151{,}936$ rows; FRA edits the two declared
answer rows using the $4{,}096$-dimensional difference in
Eq.~(\ref{eq:edit}).

\subsection{Minimum-change answer rows}
\label{sec:app-writeback}

The write-back in Eq.~(\ref{eq:edit}) is the unique solution to
\begin{equation}
    \min_{{\bm{a}}_{\mathrm{fake}}-{\bm{a}}_{\mathrm{real}}=\beta{\bm{w}}'}
    \lVert{\bm{a}}_{\mathrm{fake}}-{\bm{w}}_{\mathrm{fake}}\rVert^2
    +\lVert{\bm{a}}_{\mathrm{real}}-{\bm{w}}_{\mathrm{real}}\rVert^2.
    \label{eq:minimum-edit}
\end{equation}
The stationary condition gives
${\bm{a}}_{\mathrm{fake}}+{\bm{a}}_{\mathrm{real}}
={\bm{w}}_{\mathrm{fake}}+{\bm{w}}_{\mathrm{real}}$,
so the optimal pair retains the original midpoint. Combining this identity
with the prescribed difference gives Eq.~(\ref{eq:edit}); strict convexity
ensures uniqueness. The scale in Eq.~(\ref{eq:encoding-scale}) also retains
the original distance between the answer rows. Together, these properties
determine the write-back directly from the fitted readout and the original
answer rows.

\subsection{Training fit diagnostics}
\label{sec:app-training-diagnostics}
\begin{figure}[!hb]
\centering
\includegraphics[width=\textwidth]{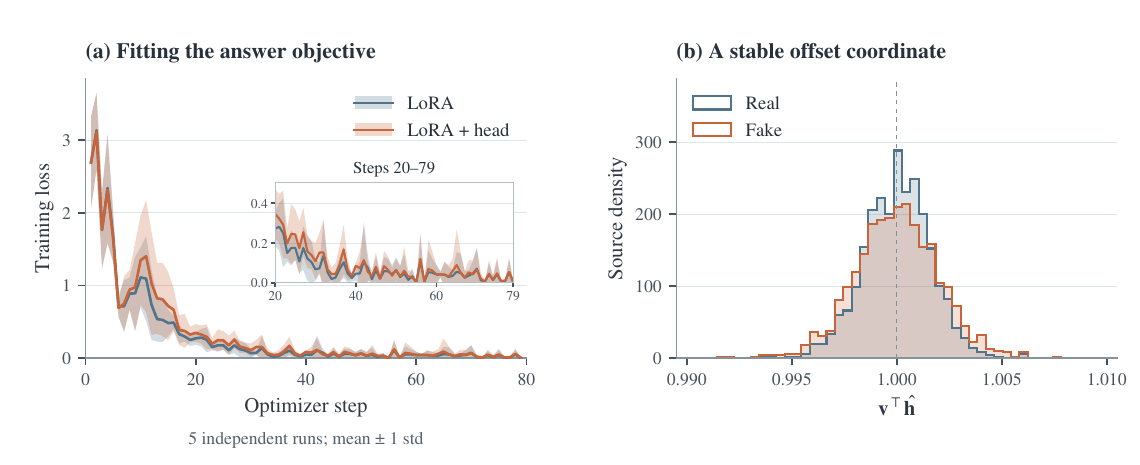}
\caption{\textbf{Training fit and carrier stability.} (a) Answer-token training loss for LoRA with a frozen vocabulary head (LoRA) and a jointly trained vocabulary head (LoRA + head), using the same $2{,}500$ training images. Curves and shaded bands show the mean and one standard deviation over five independent runs; the inset enlarges steps $20$--$79$. (b) Distributions of the carrier projection ${\bm{v}}^\top\hat{{\bm{h}}}$ for real and fake training images. Both distributions concentrate near one, with an overall coefficient of variation of $0.18\%$, supporting the use of ${\bm{v}}$ to encode an approximately constant readout offset.}
\label{fig:evidence}
\end{figure}

Figure~\ref{fig:evidence}(a) shows that both LoRA variants reduce the answer-token training loss to similarly low levels over five independent runs. Jointly training the vocabulary head follows a similar optimization trajectory to keeping it frozen. Despite their similarly low training losses, both variants transfer less effectively than FRA in
Table~\ref{tab:main-comparison}.

Figure~\ref{fig:evidence}(b) verifies that the carrier $\bm{v}$ provides an approximately constant projection on training images, allowing a readout offset to be encoded through the existing weights. The ridge-regularized empirical counterpart of Eq.~(\ref{eq:vconst}) fixes the training mean of ${\bm{v}}^\top\hat{{\bm{h}}}$ to one while minimizing a regularized variance objective. The horizontal axis plots this projection for real and fake training images. When the projection stays close to one, adding $-b{\bm{v}}$ to the readout weights contributes
\[
    (-b{\bm{v}})^\top\hat{{\bm{h}}}
    =-b({\bm{v}}^\top\hat{{\bm{h}}})\approx-b.
\]
Thus the carrier implements an approximately constant bias through the existing weight matrix, without an additional bias parameter. Notably, the two class distributions overlap tightly near one, supporting the carrier's role as a stable offset coordinate. The measured coefficient of variation is $0.0018$ ($0.18\%$) overall and $0.0016$ on real images. The minimum projection is $0.9917$. The carrier ranks the training classes near chance and is nearly orthogonal to the forensic direction. Its near-constant behavior is measured on the training distribution; target-domain behavior depends on the target features.

\subsection{Transfer across generator families}
\label{sec:app-mnw-finegrained}

To resolve the transfer results by generator family,
Table~\ref{tab:mnw-finegrained} compares FRA with the SD1.4-trained baselines
from Table~\ref{tab:main-comparison} and the frozen Qwen3-VL reference on MNW.
We group its subsets by named model series or providers, retaining their
versions and task variants. Each displayed group averages its constituent
subsets equally, while Mean averages all subsets; Others collects the
remaining subsets.

\begin{table}[!htbp]
\centering
\caption{\textbf{Fine-grained detection on MNW using SD1.4 training data.}
Fake recall (\%) uses the same checkpoints and method variants as
Table~\ref{tab:main-comparison}. Columns group named model series or providers;
parentheses give subset counts. Others contains the remaining subsets.
Each subset contains $25$ images. Mean averages all $65$ subsets equally;
bold marks the best displayed value per column.}
\label{tab:mnw-finegrained}
\begingroup
\footnotesize
\setlength{\tabcolsep}{3pt}
\renewcommand{\arraystretch}{1.12}
\resizebox{\textwidth}{!}{%
\begin{tabular}{@{}l*{11}{c}@{}}
\toprule
Method & \begin{tabular}[c]{@{}c@{}}Firefly\\(3)\end{tabular} & \begin{tabular}[c]{@{}c@{}}Seedream\\(2)\end{tabular} & \begin{tabular}[c]{@{}c@{}}FLUX\\(6)\end{tabular} & \begin{tabular}[c]{@{}c@{}}OpenAI\\(8)\end{tabular} & \begin{tabular}[c]{@{}c@{}}Google\\(3)\end{tabular} & \begin{tabular}[c]{@{}c@{}}Midjourney\\(4)\end{tabular} & \begin{tabular}[c]{@{}c@{}}SD\\(6)\end{tabular} & \begin{tabular}[c]{@{}c@{}}Kling\\(4)\end{tabular} & \begin{tabular}[c]{@{}c@{}}MAI\\(3)\end{tabular} & \begin{tabular}[c]{@{}c@{}}Others\\(26)\end{tabular} & Mean $\uparrow$ \\
\midrule
Frozen Qwen3-VL & 22.67 & 20.00 & 32.00 & 36.00 & 52.00 & 46.00 & 59.33 & 43.00 & 34.67 & 60.15 & 48.06 \\
UnivFD & 64.00 & 80.00 & 74.00 & 58.00 & 89.33 & 82.00 & 82.67 & 87.00 & 85.33 & 80.46 & 77.66 \\
Effort & 72.00 & 76.00 & 60.00 & 54.00 & 90.67 & 72.00 & 62.67 & 72.00 & 77.33 & 78.62 & 71.69 \\
B-Free$^\dagger$ & 52.00 & 44.00 & 44.00 & 63.50 & 32.00 & 48.00 & 41.33 & 73.00 & 12.00 & 41.85 & 45.66 \\
DDA$^\dagger$ & 85.33 & 58.00 & 36.67 & 61.00 & 72.00 & 67.00 & 75.33 & 52.00 & 56.00 & 74.31 & 66.52 \\
Deep-VRM$^\ddagger$ & 61.33 & 52.00 & 64.00 & 52.50 & 68.00 & 61.00 & 60.67 & 50.00 & 86.67 & 78.15 & 67.63 \\
\midrule
\textbf{FRA} & \textbf{90.67} & \textbf{88.00} & \textbf{91.33} & \textbf{76.50} & \textbf{96.00} & \textbf{83.00} & \textbf{93.33} & \textbf{91.00} & \textbf{94.67} & \textbf{93.23} & \textbf{90.15} \\
\bottomrule
\end{tabular}%
}
\endgroup
\end{table}

FRA improves average fake recall over the compared baselines in the displayed
MNW groups. The gains extend across commercial providers and model series
beyond Stable Diffusion. The OpenAI group remains more challenging than the
other displayed groups, showing variation in transfer across generation
systems even after readout alignment.

\subsection{Readout sensitivity}
\label{sec:app-readout-sensitivity}

\begin{figure}[!htbp]
\centering
\includegraphics[width=\textwidth]{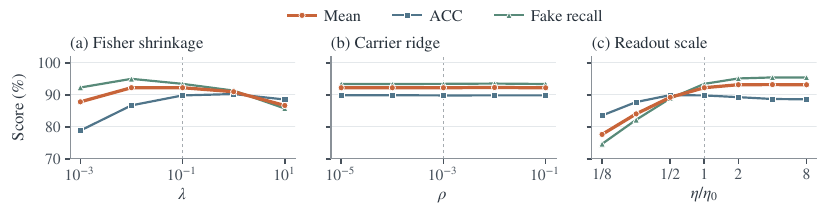}
\caption{\textbf{Readout sensitivity.} One factor varies at a time, with the
offset re-estimated on real training images. Mean averages the six benchmarks excluding Chameleon.
Vertical dashed lines mark defaults; $\eta_0$ is the scale estimated from training data.}
\label{fig:parameter-sensitivity}
\end{figure}

Figure~\ref{fig:parameter-sensitivity} shows stable performance across the
tested carrier ridges. Fisher shrinkage works best near the default, while
the scale estimated from training data lies on a performance plateau. Downweighting the
forensic term reduces Mean, consistent with the direction ablation.

\subsection{Robustness to image perturbations}
\label{sec:app-robustness}

\begin{figure}[!ht]
\centering
\includegraphics[width=\textwidth]{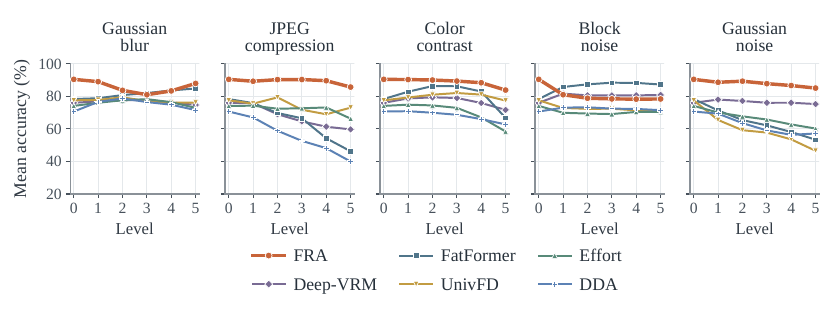}
\caption{\textbf{Robustness to image perturbations.}
Mean accuracy on a fixed seven-benchmark panel for FRA and five published
baselines. Level zero denotes clean images.}
\label{fig:robustness}
\end{figure}

We reuse the checkpoints from the main comparison under the unified
SD1.4 training setting with $2{,}500$ images, without retraining or threshold
adjustment for perturbations. The fixed evaluation panel contains $256$
records per benchmark, totaling $1{,}792$ records from $1{,}791$ unique
images across all $149$ subsets of the seven benchmarks. Sampling is
stratified by subset and label, independently of model outputs. We apply
Gaussian blur, JPEG compression, color-contrast changes, block noise, and
Gaussian noise at five levels each.

On this panel, FRA achieves $90.33\%$ clean accuracy and $85.68\%$ mean
accuracy across the $25$ perturbed conditions, ranking first among all
$13$ evaluated methods and reference configurations.
Figure~\ref{fig:robustness} displays FRA and five published baselines from
this comparison. The strongest published baseline, Deep-VRM, averages
$75.32\%$, giving FRA a margin of
$10.36$ percentage points.

Figure~\ref{fig:robustness} shows that FRA maintains a clear advantage under
JPEG compression and Gaussian noise, and remains comparatively stable
under color-contrast changes. Block noise causes a larger drop, with
FatFormer and Deep-VRM performing better in this setting. The aggregate
advantage therefore reflects robustness across the evaluated perturbations,
with residual sensitivity to localized corruption.

\subsection{Full MLLM versus its vision encoder}
\label{sec:app-mllm-vit}

\begin{table}[htbp]
\centering
\caption{\textbf{Paired comparison of full MLLM and vision-only features.}
Scores (\%) with FRA and frozen feature extractors on seven shared
benchmarks. Mean equally averages the displayed benchmarks. Bold marks the
better result within each backbone pair, including ties.}
\label{tab:mllm-vit-comparison}
\begingroup
\small
\setlength{\tabcolsep}{3pt}
\renewcommand{\arraystretch}{1.15}
\resizebox{\textwidth}{!}{%
\begin{tabular}{@{}ll*{8}{c}@{}}
\toprule
Backbone & Features & AIGINow & DRCT2M & EvalGEN & GPTImage2 & MNW & \shortstack{T2ICoRe\\Bench} & Chameleon & Mean $\uparrow$ \\
\midrule
Qwen3-VL-8B & MLLM & 92.94 & 86.72 & \textbf{97.95} & \textbf{86.11} & \textbf{90.15} & \textbf{99.59} & \textbf{84.26} & \textbf{91.10} \\
 & ViT & \textbf{93.11} & \textbf{88.60} & \textbf{97.95} & 30.82 & 75.82 & 79.31 & 79.19 & 77.83 \\
\midrule
Qwen3.5-9B & MLLM & \textbf{95.53} & 78.12 & \textbf{99.55} & \textbf{77.40} & \textbf{86.83} & \textbf{99.50} & \textbf{82.10} & \textbf{88.43} \\
 & ViT & 93.72 & \textbf{84.31} & \textbf{99.55} & 24.07 & 83.88 & 83.76 & 76.45 & 77.96 \\
\midrule
InternVL3.5-8B & MLLM & \textbf{97.75} & \textbf{80.74} & \textbf{94.55} & \textbf{45.89} & 52.00 & \textbf{97.67} & \textbf{69.38} & \textbf{76.85} \\
 & ViT & 96.47 & 76.34 & 94.09 & 43.74 & \textbf{60.31} & 94.68 & 66.34 & 76.00 \\
\midrule
deepseek-vl2-small & MLLM & 94.67 & \textbf{85.78} & \textbf{98.41} & \textbf{79.35} & \textbf{79.08} & \textbf{99.21} & \textbf{79.12} & \textbf{87.95} \\
 & ViT & \textbf{97.50} & 84.86 & 95.45 & 22.50 & 64.49 & 95.79 & 70.09 & 75.81 \\
\midrule
Kimi-VL-A3B-Instruct & MLLM & 91.47 & 83.07 & 91.36 & \textbf{82.09} & 68.00 & 94.70 & \textbf{80.60} & \textbf{84.47} \\
 & ViT & \textbf{93.11} & \textbf{84.79} & \textbf{99.32} & 37.87 & \textbf{85.97} & \textbf{97.15} & 75.28 & 81.93 \\
\midrule
GLM-4.6V-Flash & MLLM & \textbf{96.00} & 83.88 & 95.45 & \textbf{71.23} & 77.54 & \textbf{97.73} & \textbf{75.89} & \textbf{85.39} \\
 & ViT & 82.42 & \textbf{85.43} & \textbf{97.73} & 31.80 & \textbf{90.34} & 79.36 & 70.44 & 76.79 \\
\bottomrule
\end{tabular}%
}
\endgroup
\end{table}

To assess the contribution of the language-model stack, we compare FRA
on each frozen MLLM's final representations with FRA on its frozen vision
encoder alone. Table~\ref{tab:mllm-vit-comparison} pairs these settings
within each backbone on the same seven benchmarks, with full-MLLM results
from Table~\ref{tab:backbone-comparison}.

The full MLLM improves the shared-benchmark mean for every backbone and
consistently improves detection on GPTImage2 and Chameleon. The gains vary across
targets: vision-only features perform better on MNW for InternVL, Kimi,
and GLM, and remain competitive on several other benchmarks. These paired
results suggest that processing visual features through the language-model
stack can make them more useful for detection, with benefits depending on
the backbone and target distribution.

\subsection{Baseline detection geometry on DRCT2M}
\label{sec:app-baseline-geometry}

\begin{figure}[htbp]
\centering
\includegraphics[width=\textwidth]{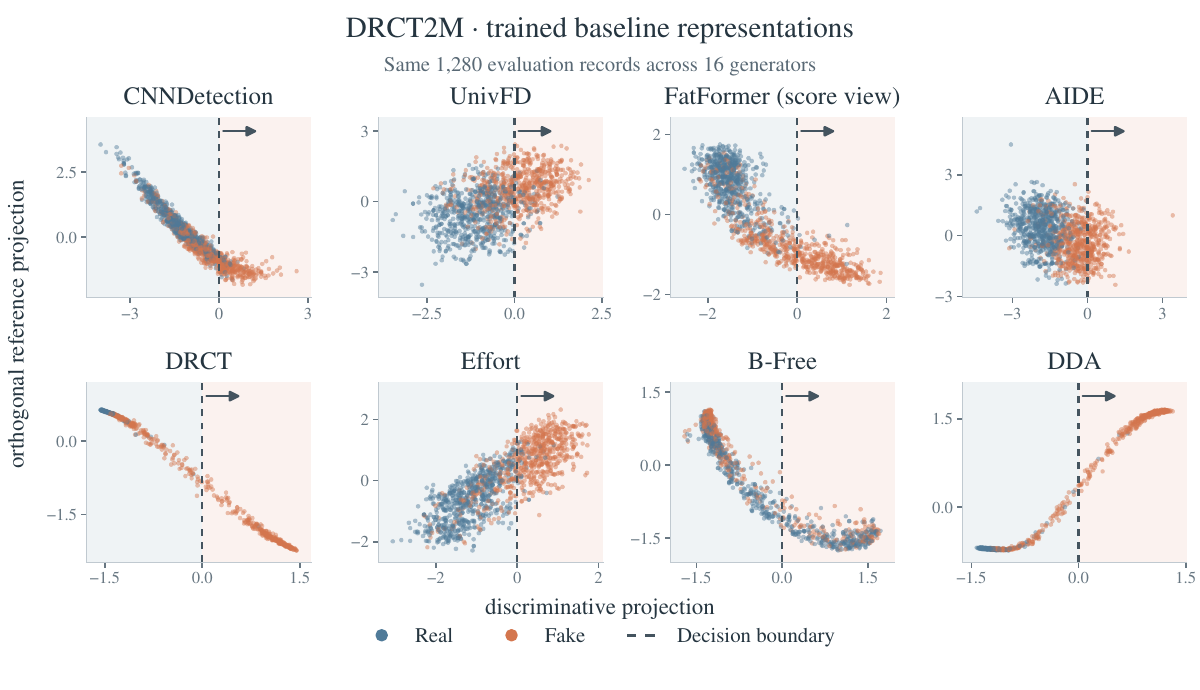}
\caption{\textbf{Baseline detection geometry on DRCT2M.} For each trained baseline detector, we visualize its features in a two-dimensional score space. The horizontal axis is the standardized discriminative projection along the detector's decision direction, and the vertical axis is the projection onto an orthogonal reference direction. The direction of the arrow represents the direction judged as fake. Notably, FatFormer uses a score--principal-component view to accommodate its input-conditioned head. Dashed lines mark the inherited decision boundaries.}
\label{fig:baselines-drct2m}
\end{figure}

Figure~\ref{fig:baselines-drct2m} compares eight detectors trained on the same 2,500 training images and evaluated on the same 1,280 test images spanning 16 DRCT2M generators. The horizontal axis shows each detector's standardized discriminative projection along its decision direction, and the vertical axis shows the projection onto an orthogonal reference direction. FatFormer uses a score--principal-component view to accommodate its input-conditioned decision head. Overall, CNNDetection, AIDE, and B-Free show substantial class overlap, while UnivFD, Effort, and DDA exhibit clearer separation but still place some fake samples on the real side of the inherited boundary. These views show that real/fake training does not guarantee class separation or well-placed decision boundaries on unseen generators. These observations, together with FRA's results in Table~\ref{tab:main-comparison}, suggest that sufficiently discriminative pretrained features can support competitive detection through hyperplane adaptation alone, which underscores the importance of both representation quality and boundary alignment.

\subsection{Qualitative answer preservation}
\label{sec:app-qualitative}

\begin{figure}
    \centering
    \includegraphics[width=\linewidth]{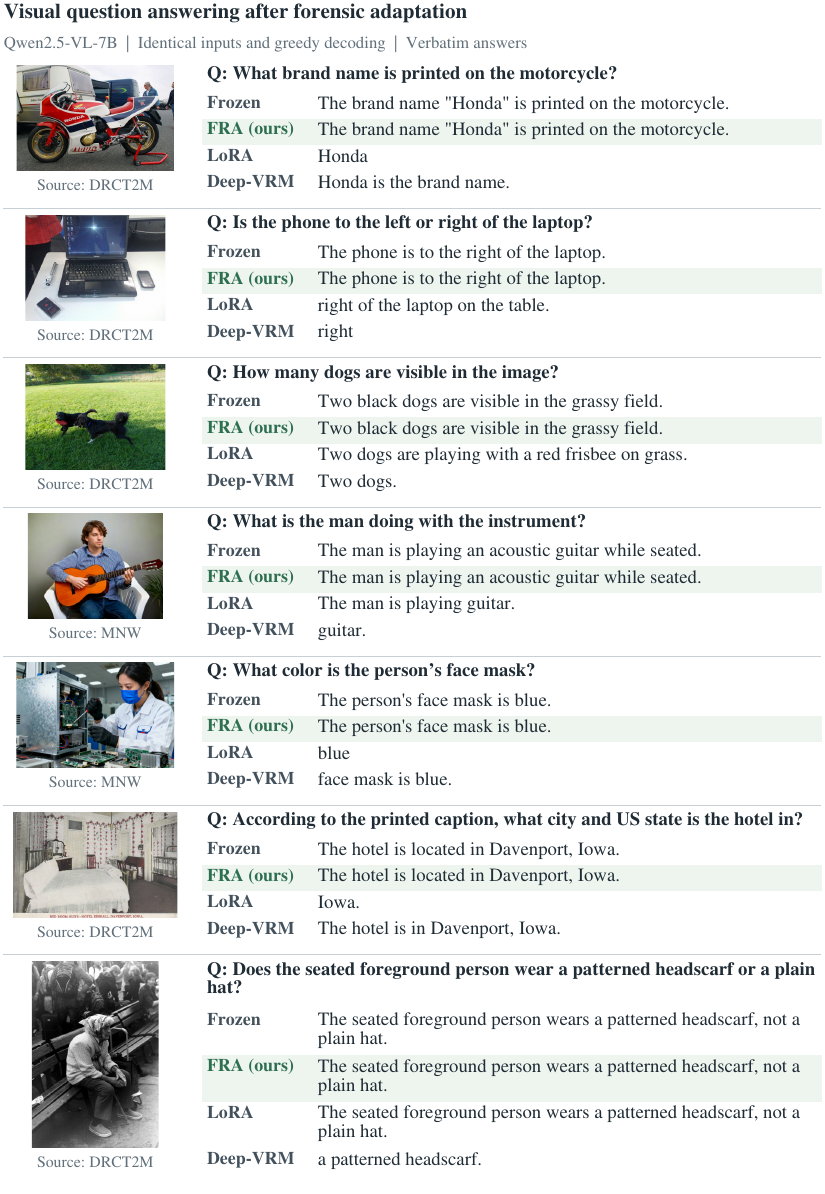}
    \caption{\textbf{Ordinary visual question answering after forensic adaptation.}
    Frozen, FRA, LoRA, and Deep-VRM share Qwen2.5-VL-7B and receive identical
    inputs with greedy decoding. FRA reproduces the frozen model's answers
    in all seven examples. The motorcycle, desk, dogs, hotel, and headscarf
    images are from DRCT2M~\citep{chen2024drct}; the guitar and face mask
    images are from MNW~\citep{roca2026mnw}.}
    \label{fig:vqa-preservation-qwen25}
\end{figure}

\begin{figure}
    \centering
    \includegraphics[width=\linewidth]{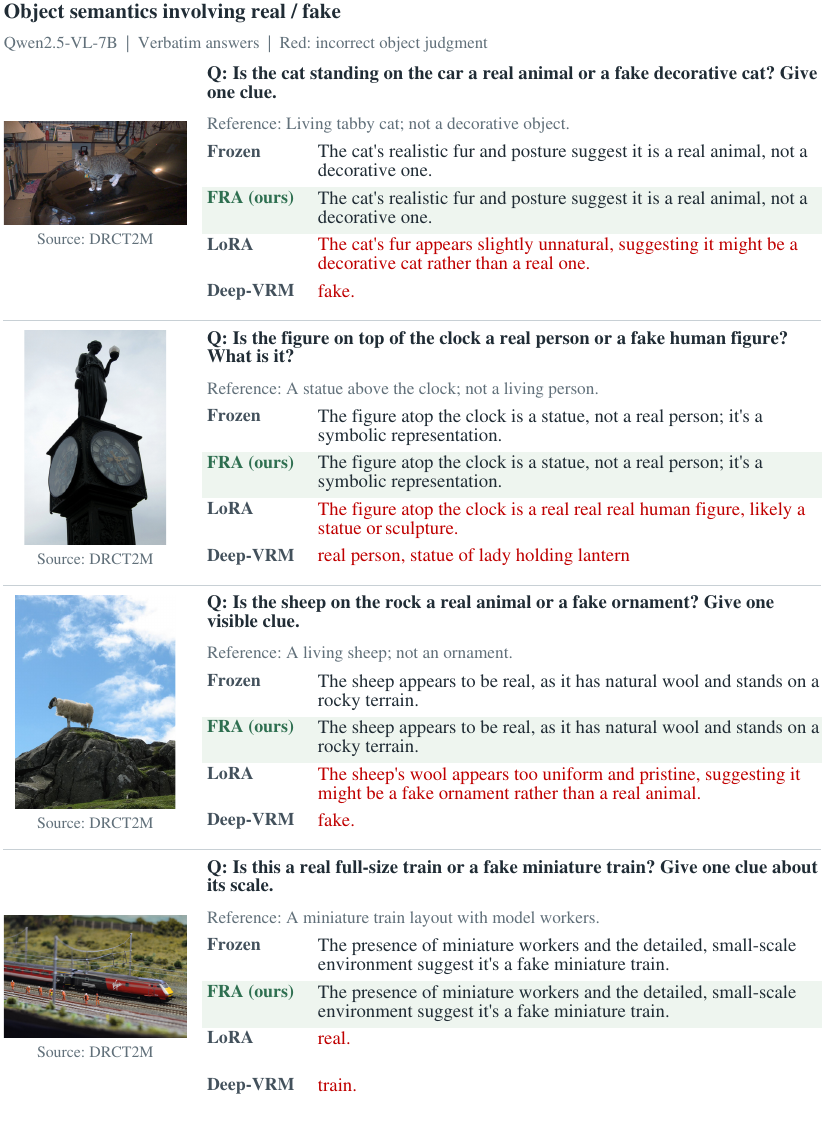}
    \caption{\textbf{Object semantics of real and fake.}
    All four images are from DRCT2M~\citep{chen2024drct}.
    The Qwen2.5-VL-7B variants answer questions about living animals,
    a human statue, and a miniature train, testing the meanings of
    \emph{real} and \emph{fake} when describing objects. FRA preserves
    the frozen model's judgments and explanations in all four cases.
    Red text marks incorrect or incomplete object judgments from
    LoRA and Deep-VRM.}
    \label{fig:vqa-real-fake-semantics}
\end{figure}

\begin{figure}
    \centering
    \includegraphics[width=\linewidth]{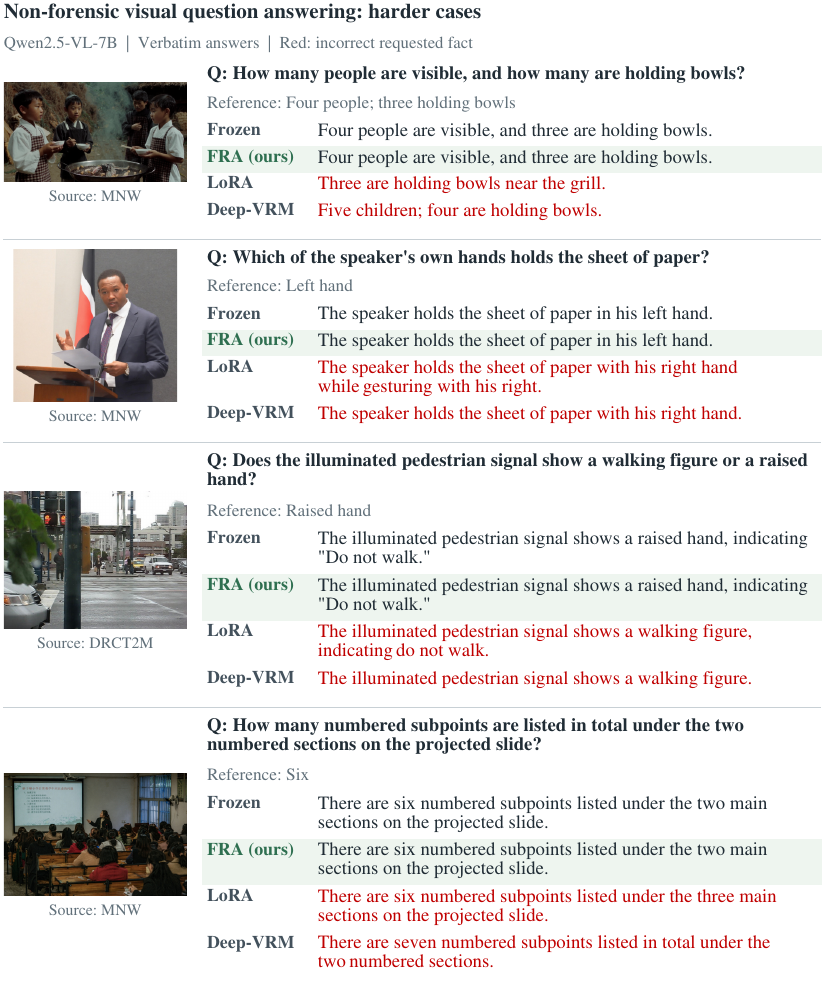}
    \caption{\textbf{Answer preservation on more demanding visual questions.}
    Qwen2.5-VL-7B variants are compared on conditional counting, a
    hand--object relation, pedestrian signal recognition, and counting
    subpoints on a projected slide. The images of people holding bowls,
    a speaker, and a projected slide are from MNW~\citep{roca2026mnw};
    the pedestrian signal image is from DRCT2M~\citep{chen2024drct}.
    FRA matches the frozen model's correct responses in all four examples.
    Red text marks incorrect or incomplete responses from LoRA and Deep-VRM.}
    \label{fig:vqa-scaled-cases}
\end{figure}

Figures~\ref{fig:vqa-preservation-qwen25}--\ref{fig:vqa-scaled-cases}
provide $15$ qualitative comparisons on Qwen2.5-VL-7B, covering ordinary
visual questions, object-level meanings of real and fake, and more
demanding visual judgments. All four variants share this backbone and
receive identical inputs. These examples complement the quantitative FRA
and LoRA results on Qwen3-VL-8B in Section~\ref{sec:exp-behavior}.

\clearpage

\subsection{Forensic Structure in Frozen MLLM Representations}
\begin{figure}
    \centering
    \includegraphics[width=\linewidth]{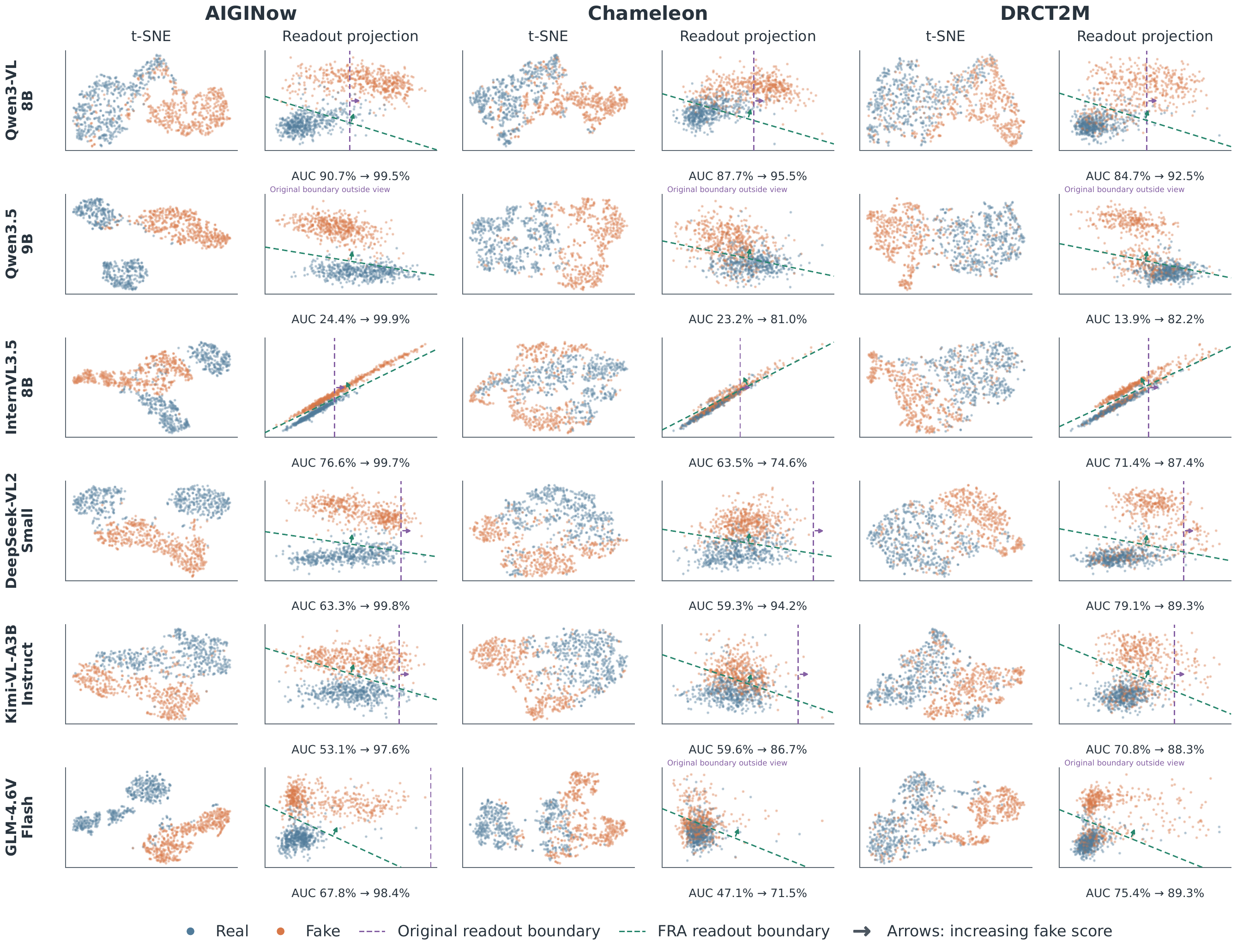}
    \caption{\textbf{Frozen representations and readout alignment across MLLM backbones and benchmarks.} Each pair shows frozen-feature t-SNE (left) and projections onto the span of the original and FRA readout directions (right). Projected features are centered for visualization, with both boundaries shifted accordingly. Blue/orange denote real/fake. Purple/green dashed lines mark original/FRA boundaries. Arrows indicate increasing fake scores. AUC reports original-to-FRA changes. Axis ticks are omitted for clarity.}
    \label{fig:tsne and readout}
\end{figure}

To further support our motivation, we examine across all six MLLM backbones whether frozen representations already contain forensic information and whether the native verbalizer fully exploits it. For AIGINow, Chameleon, and DRCT2M, we randomly sample 500 real and 500 fake deduplicated images each, use the same images for every backbone, and take the final hidden state from which the frozen model predicts its real/fake answer. We use t-SNE to reveal whether real/fake structure exists in the frozen representations, and a projection onto the span of the original and FRA readout directions, which preserves both decision scores, to show how well each readout exploits it. As shown in Figure~\ref{fig:tsne and readout}, real and fake images form distinct structure in the frozen representations of every backbone and benchmark. Yet the native readout direction often fails to separate them, whereas FRA, by realigning the readout direction with SD1.4 data alone, separates them clearly on the same frozen features, with consistently higher AUC. Forensic information is thus present but under-used by the native verbalizer.

\end{document}